\documentclass[11pt]{article}
\usepackage[letterpaper,margin=1in]{geometry}
\usepackage[T1]{fontenc}
\usepackage{lmodern,microtype}
\usepackage{amsmath,amssymb,booktabs,tabularx,graphicx}
\usepackage[numbers,sort&compress]{natbib}
\usepackage[hidelinks]{hyperref}
\graphicspath{{figures/}}
\newcolumntype{Y}{>{\raggedright\arraybackslash}X}
\newcommand{\method}{BCOS}

\newcommand{\E}{\mathbb{E}}
\title{\textbf{Budget-Conditioned Operator Scheduling\\ for Language Model Program Search}}
\author{Cai Li\\Shenzhen Zhenliang Information Technology Co., Ltd.\\{\small\href{mailto:caili5104@gmail.com}{\texttt{caili5104@gmail.com}}}\\[0.8em]\begin{tabular}{@{}c@{\qquad}c@{}}wangbobo & tianhaide\\{\small\href{mailto:wangbobo@heyxiaoniu.cn}{\texttt{wangbobo@heyxiaoniu.cn}}} & {\small\href{mailto:tianhaideyeah@163.com}{\texttt{tianhaideyeah@163.com}}}\\[0.55em]zhouziqi & fansichi\\{\small\href{mailto:jazhouzq@163.com}{\texttt{jazhouzq@163.com}}} & {\small\href{mailto:fansichi@qq.com}{\texttt{fansichi@qq.com}}}\end{tabular}}
\hypersetup{pdfauthor={Cai Li, wangbobo, tianhaide, zhouziqi, fansichi}}
\date{8 December 2026}

\newcommand{\BCOSAbstractResult}{In the original DeepSeek pooled comparison (75 complete paired problems), three-step \method{} passed 28, matched one-step passed 31, and LinUCB passed 29. The difference against matched one-step was $-4.0$ percentage points (95\% CI $[-13.3, +4.0]$).}
\newcommand{\BCOSConclusionResult}{In the pooled comparison, changing the planning horizon changed the action in 10 of 108 replayed decisions with multiple legal actions. The observed official pass difference versus the matched one-step policy was $-4.0$ points, with 95\% CI $[-13.3, +4.0]$.}
\newcommand{\BCOSResultRows}{%
Disjoint test4 & 6 & 1 & 1 & 2 & +0.0 [+0.0, +0.0] & -16.7 [-50.0, +0.0] \\
Repeat test5 & 8 & 2 & 2 & 2 & +0.0 [-37.5, +37.5] & +0.0 [+0.0, +0.0] \\
Frozen unlocked & 61 & 25 & 28 & 25 & -4.9 [-14.8, +4.9] & +0.0 [-13.1, +13.1] \\
Pooled original & 75 & 28 & 31 & 29 & -4.0 [-13.3, +4.0] & -1.3 [-12.0, +9.3] \\
Pooled with repeats & 75 & 29 & 37 & 28 & -10.7 [-20.0, -1.3] & +1.3 [-8.0, +10.7] \\
}
\newcommand{\BCOSCohortRows}{%
Disjoint test4 & 14 & 7 & 1 & 6 & 6 \\
Repeat test5 & 45 & 31 & 6 & 8 & 8 \\
Frozen unlocked & 61 & 0 & 0 & 61 & 61 \\
}
\newcommand{\BCOSOperatorRows}{%
BCOS 3-step & 105 (95\%) & 5 (5\%) & 1 (1\%) & 26 & 543,841 \\
Matched 1-step & 92 (84\%) & 17 (15\%) & 1 (1\%) & 25 & 538,025 \\
LinUCB & 89 (82\%) & 18 (17\%) & 2 (2\%) & 28 & 552,431 \\
}
\newcommand{\BCOSFitStates}{34}
\newcommand{\BCOSFitTasks}{9}
\newcommand{\BCOSFitCounts}{19, 27, and 22}
\newcommand{\BCOSSpend}{2.5666}
\newcommand{\BCOSCalls}{556}
\newcommand{\BCOSLength}{28}
\newcommand{\BCOSDisagreements}{10}
\newcommand{\BCOSDecisionCount}{108}
\newcommand{\BCOSBlindDiff}{10}
\newcommand{\BCOSFreeDiff}{8}
\newcommand{\BCOSRejects}{154,721}
\newcommand{\BCOSNodes}{361,640}
\newcommand{\BCOSRemaining}{8, 2, and 0}
\newcommand{\BCOSUnjudged}{0}
\newcommand{\BCOSAdjOne}{1.000}
\newcommand{\BCOSAdjBandit}{1.000}
\newcommand{\BCOSQwenRows}{%
Tight original & 76 & 13 & 17 & 13 & 13 & $-5.3\ [-14.5, +3.9]$ \\
Relaxed original & 76 & 20 & 17 & --- & --- & $+3.9\ [-3.9, +11.8]$ \\
Tight repeat & 78 & 13 & 14 & --- & --- & $-1.3\ [-9.0, +6.4]$ \\
Tight combined & 152 & 26 & 31 & --- & --- & $-3.3\ [-9.9, +3.3]$ \\
}
\newcommand{\BCOSQwenOriginalCalls}{1491}
\newcommand{\BCOSQwenOriginalLength}{112}
\newcommand{\BCOSQwenRepeatCalls}{429}
\newcommand{\BCOSQwenRepeatLength}{40}
\newcommand{\BCOSQwenCombinedEffect}{-3.3}
\newcommand{\BCOSQwenCombinedCI}{[-9.9, +3.3]}
\newcommand{\BCOSQwenCombinedP}{0.432}
\newcommand{\BCOSQwenTightStops}{86}
\newcommand{\BCOSQwenRepeatStops}{53}
\newcommand{\BCOSQwenOriginalExtra}{5.2}
\newcommand{\BCOSQwenRepeatExtra}{1.8}
\newcommand{\BCOSTransportRows}{%
Original, 30 s & 77/126 & 7 & 8 & 8 & -2.4 [-14.3, +9.5] \\
Repeat, 75 s & 2/126 & 8 & 14 & 7 & -14.3 [-28.6, +0.0] \\
}
\newcommand{\BCOSRepairEffect}{-10.7}
\newcommand{\BCOSRepairCI}{[-20.0, -1.3]}
\newcommand{\BCOSRepairExact}{0.057}
\newcommand{\BCOSRepairWins}{3}
\newcommand{\BCOSRepairLosses}{11}
\newcommand{\BCOSRepairTies}{61}

\newcommand{\BCOSShortTimeouts}{71}
\newcommand{\BCOSShortFailedExplore}{92}
\newcommand{\BCOSShortFailedTotal}{97}
\newcommand{\BCOSShortHOneReflect}{14}
\newcommand{\BCOSShortHOneReflectSuccess}{12}
\newcommand{\BCOSLongHOneReflect}{11}
\newcommand{\BCOSLongHOneReflectSuccess}{10}

\begin{document}
\maketitle
\begingroup
\renewcommand{\thefootnote}{}
\footnotetext{Code and artifacts: \url{https://github.com/caili5104-811229/bcos-program-search}}
\endgroup

\begin{abstract}
A test-time program search policy must choose an operator while preserving
enough budget to use any feedback it obtains. We present Budget-Conditioned
Operator Scheduling (\method), a receding-horizon policy that fits paired
operator transitions on development problems and applies the same terminal
public-score objective at each node of a token- and request-constrained tree.
Repair and mutation required larger prompt reservations than fresh sampling
in a controlled development probe. A preliminary experiment confirmed that
these reservations can terminate search even when candidate slots remain.
We compare the planner with a one-step policy sharing its transition model
and with LinUCB from identical valid, unlocked prefixes. \BCOSAbstractResult{}
Replacing 42 transport-affected blocks with their 75-second repeats
changed that difference to $\BCOSRepairEffect{}$ points in a
fault-selected sensitivity analysis.
In a separate Qwen4-35B-A3B pilot, two tight-budget draws from the same
prefixes gave a task-clustered difference of $\BCOSQwenCombinedEffect{}$
percentage points against the matched one-step policy
(95\% CI $\BCOSQwenCombinedCI{}$). Neither generator study establishes a
reliable hidden-test gain from three-step planning.
A historical audit covered 76 public-score locks, of which 51 passed
the official tests. Stopping at lock would save 43.4\% of accounted
tokens. An independent suffix oracle recovered four of the 25 locked
failures, raising passes from 51 to 55 of 76.
\end{abstract}
\noindent\textbf{Keywords} \; language model agents, program search,
operator scheduling, test-time compute, resource accounting

\section{Introduction}
\label{sec:intro}

Consider a system that has one runnable solution, a failing public example,
and enough tokens to make another call. It can repair the solution using
that example, ask for a different implementation, or sample an independent
solution from the problem statement. The two edit operations carry the
current source and verification evidence in their prompts. An edit can
consume the balance needed to act on the next diagnostic. A fresh sample can
leave more room, but it discards the incumbent as a prompt input. The same
choice arises when the evaluation budget is larger than the number of calls
admitted by the remaining tokens.

In the DeepSeek development probe, we measured the distinction on 14
shared states. Explore,
Reflect, and Mutate used means of 2,531, 3,347, and 3,628 accounted tokens.
Their average admission reservations were 6,583, 8,419, and 8,425 tokens.
The difference between cost and admission matters because a controller must
reserve the configured maximum completion before learning the actual
usage. In a preliminary tight-budget study, 142 of 256 continuation
trajectories reached the token admission boundary while candidate slots
remained. With the same prefixes and a relaxed allowance, neither matched
planning policy reached that boundary. These observations motivate a
direct comparison between optimizing the next action and optimizing what
can be accomplished over the next few affordable actions.

\method{} fits a joint distribution over public outcomes and resource
costs from controlled development interventions. A local weighted model
retains the score, diagnosis, stall count, runnable-source indicator,
timeout fraction, and source length of the incumbent. For each admissible
root, the scheduler propagates these outcomes through a finite tree and
maximizes expected terminal public-score gain at every depth. The same
recursion at horizon one isolates the role of future actions. Both policies
execute a single call before replanning with its real outcome. The
independent endpoint is whether the selected source passes all official
tests.

The public selector defines the scope of the method. It keeps the earliest
valid candidate tied at the public ceiling. Scheduling can change the
submitted source before that ceiling is reached. Once it is reached,
continuing can add candidates to the pool while leaving the submission
fixed. We measure this boundary separately by replaying full trajectories
and independently grading frozen suffix programs. This connects the
planning horizon to the point at which an operator decision can still
affect the endpoint.

Our empirical contributions are a cost-controlled operator comparison on
common unlocked prefixes, a same-state replay that measures when the
horizon changes an action, and an independent audit of public-score
saturation. The primary cohort consists of previously unused LiveCodeBench
tasks in this project. The DeepSeek Flash study includes a test5 repeat
cohort. A separate Qwen pilot tests tight and relaxed token allowances
and repeats the tight-budget comparison from the same starting states
to measure sensitivity to fresh continuation draws.

\section{Related Work}
\label{sec:related}

\paragraph{Test-time program search.}
GraphAHA allocates a finite inference budget to sampling, reasoning,
implementation, and repair. It uses hierarchical Thompson sampling over
a graph that merges equivalent programs and shares their search statistics.
On LiveCodeBench and CodeContests, it uses public feedback during search
and reserves hidden tests for evaluation. Its budget analysis shows a
startup cost for generating sketches at low budgets, even when methods are
matched on token use \citep{graphaha}. BCOS fixes the search interface and
uses development transitions to estimate how the next operation changes
both the public state and the resources available for follow-up operations.

S* combines parallel sampling and iterative debugging, then generates
inputs that help distinguish competing programs \citep{sstar}. PATSSEL
usually generates both a debugging candidate and a regenerated candidate
and uses tests to choose between them. It also studies routers that choose
before generating either candidate \citep{patssel}. In matched-budget
experiments, Reason-Code finds limited differences between UCB-guided
search and simpler iterative repair at low budgets \citep{reasoncode}.
On a subset of residual LiveCodeBench failures, fresh sampling recovered
more solutions than repair with execution traces \citep{tracelimits}.
These results motivate comparing short-horizon planning with simple
scheduling policies under the same public feedback.

\paragraph{Adaptive operator selection.}
Da Costa et al.\ formulate operator selection in evolutionary search using
dynamic multi-armed bandits, addressing changes in the relative utility of
operators over a run \citep{aos}. TIDE uses UCB to allocate crossover and
mutation prompts, and REvolution adapts prompt-strategy probabilities for
successful and failing RTL designs \citep{tide,revolution}. EPOCH adapts
operator probabilities to improve the joint coverage of training instances
by a portfolio of heuristics \citep{epoch}. We use a contextual bandit as a
comparison policy and a transition model to estimate the consequences of an
operator for the next public state and its remaining budget.

\paragraph{Sequential resource constraints.}
Bandits with Knapsacks studies online decisions that consume limited
resources and illustrates why the best reward-to-cost action in isolation
can be a poor allocation \citep{bwk}. Our setting borrows vector feasibility.
The return in this study is the quality of the retained program, and the
available operations change with the retained program and its diagnostics.
We use a bounded empirical planner and make no bandit regret claim.
BaSE allocates model calls across parallel search runs, and AdaEvolve
allocates resources across populations while adjusting exploration within
each population \citep{baseallocation,adaevolve}.

\paragraph{Agentic search under a budget.}
ExTS controls where a candidate tree expands when only a few evaluations are
available. Its virtual child estimates the value of opening another branch,
and quality-conditioned branching changes where the policy spends its
evaluations \citep{exts}. BCOS instead assigns value to operator choices at a
shared incumbent. It samples successor states and debits their costs before
scoring follow-up choices. The sampled paths are local computations over
stored transitions, so increasing their number does not increase the number of
candidate submissions. BAVT also uses the remaining budget in inference-time
search, emphasizing step-level value and budget-conditioned node selection
for multi-hop reasoning \citep{bavt}. Our scheduler uses transitions from
executed programs with external public scoring, and its lookahead models token, request, and candidate limits.

\paragraph{Who decides what to try.}
ReASearch places diagnosis, editing, verification, and restart decisions inside
a tool-using language model agent that maintains its own search history
\citep{reasearch}. We study a narrower decision interface. The model proposes
a program under an operator-specific prompt, while a separate controller
chooses the operator. This division lets counterfactual policies share the
generator and lets short-horizon planning run without additional model calls.
It also restricts the policy to the operators and feedback exposed by the
harness.

\paragraph{Efficiency and final quality.}
Yang and Cao distinguish the quality attained at the budget limit from the
quality reached along the way \citep{fluid}. In a controlled program-search
comparison, the choice of cost unit changes which method leads
\citep{searcheconomics}. FlashEvolve shows that short refinement attempts
with restarts can compete with archive-based search at equal token budgets
\citep{flashevolve}. We report final correctness and realized resource use
separately.

EvoAlloc decides whether a generated candidate warrants full evaluation,
partial evaluation where available, or rejection \citep{evoalloc}.
EvalAlloc uses sparse feedback during scaffold search and reserves part of
its evaluation budget to compare finalists \citep{evalalloc}. Our stopping
analysis asks how many resources were spent after the fixed public selector
had already become unable to change the submission.
LiveCodeBench supplies the dated coding tasks and official test suites
\citep{lcb}. The benchmark's temporal construction motivates a pinned task
increment. It does not establish what a particular model provider has seen.

\section{Budget-Conditioned Operator Scheduling}
\label{sec:method}

\subsection{Online problem and operator interface}

\begin{figure}[!htb]
\centering
\includegraphics[width=\linewidth]{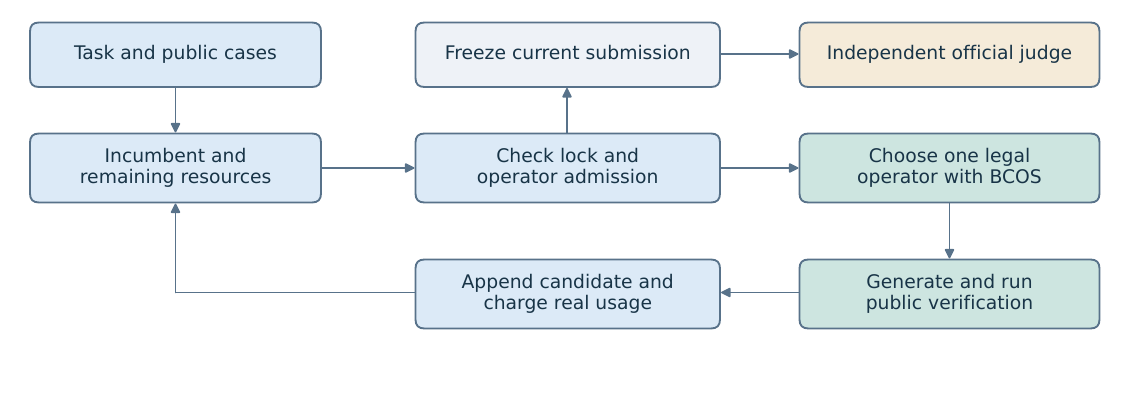}
\caption{BCOS search architecture. At a selection lock or when no action
is admissible, the runner freezes the incumbent. Otherwise, it executes
one operator and updates the state from the public verdict and actual
resource use. The official judge sees the frozen source after search.}
\label{fig:route-b-architecture}
\end{figure}

Figure~\ref{fig:route-b-architecture} shows the online search loop and
the handoff to independent evaluation.

The input to the controller is a Python programming task, its interface,
and the public cases. An append-only pool stores source text, public
verdicts, score, and arrival index. Public score is the fraction of public
cases passed by a candidate accepted by the verifier. The incumbent is
the candidate with lexicographically smallest key $(-q,\neg v,i,s)$,
where $v$ is the runner's validity flag, $i$ is arrival index, and $s$ is
the source digest. If there is no incumbent, the first call uses Explore.

At a decision with a candidate, the promptable operators are as follows.

\begin{description}
\item[Explore] Generate an independent program from the problem and
interface.
\item[Reflect] Repair the incumbent using its source and verification
evidence. The prompt includes up to two failing public case inputs and
their expected outputs.
\item[Mutate] Propose an implementation or algorithm variant using the
same incumbent and public evidence.
\end{description}

Search uses every configured resource gate. The admission check uses the
exact rendered prompt under the implementation's input bound. A call
requires enough remaining tokens for that bound plus the maximum
completion, as well as sufficient request and dollar allowance. Candidate
evaluations consume attempts, public-case slots, verifier CPU time, and
wall time. The production runner applies all of those gates before
generation. The planner models tokens, requests, and attempts, which are
the resources directly pertinent to the paired comparison. It uses the
actual current legal action set supplied by the runner.

\subsection{Observable state and local transitions}

The state $z=(q,\ell,e,c,f,m)$ contains the incumbent public score $q$, the
number of consecutive attempts without score gain $\ell$, the first
failure diagnostic $e$, an indicator $c$ that the incumbent has source,
the timeout fraction $f$ in the public verdict, and a capped bin $m$ for
source length. The source bin uses steps of 750 UTF-8 bytes with a maximum
bin index of seven. Timeout fraction is rounded to two decimal places.
The model also receives the residual resource vector $b=(t,r,n)$,
containing tokens, requests, and remaining candidates. These features
let the empirical model distinguish cases with equal score and different
repair evidence or prompt sizes.

Development data come from a fixed fit split. We sample eligible
incumbents from stored pilot trajectories and run each of the three
operators from each selected snapshot with the final generator settings.
Every intervention proposes one candidate. Its joint record contains
the state before the call, change in incumbent score, state after the
call, actual token and request cost, and admission reservation. The
same selected incumbent is visible across the three interventions.
Rows with unaccountable request errors or retry mixtures are left out of
the fitted transition distribution. They remain in the spend audit.
This procedure supplies Reflect, Mutate, and Explore examples at the
same observed states and mitigates differences in operator support
created by the behavior policy. The fit sample and provenance are
reported in Section~\ref{sec:results}.

For each operator $a$ and development record $j$, let $u_j$ be the
development task and $N_{a,u_j}$ its record count for that operator. The
distribution applies the following positive weight before normalization.
\begin{equation}
 w_j(z,a)=\frac{0.10+0.90\{1+d(z,z_j)\}^{-2}}{N_{a,u_j}} .
 \label{eq:weight}
\end{equation}
The distance $d$ is a weighted sum of score difference, diagnostic
mismatch, source-presence mismatch, timeout-share difference, and
differences in source length and capped stagnation. Appendix~\ref{app:implementation}
specifies the weights. This estimator shares evidence gradually across
states and prevents tasks with more snapshots from dominating by count.
It applies no hard support threshold. It is an empirical prior with a
finite sample, and the match can be weak where the development split
contains few examples of a failure mode.

We sort records by cost with deterministic tie-breaking and approximate
their weighted joint distribution at ten equally spaced midpoint
quantiles. A sampled record carries its entire outcome rather than
independently sampled gain and cost. This retains the association between
spending tokens and seeing a particular diagnostic. For a hypothetical
future edit, we adjust the sampled reservation by the difference in
incumbent source-size bins. The offline admission model remains an
approximation to the future prompt. The observed root admission, which
has access to the actual prompt, uses the runner's exact bound.

\subsection{One terminal objective at every horizon}

\begin{figure}[!htb]
\centering
\includegraphics[width=\linewidth]{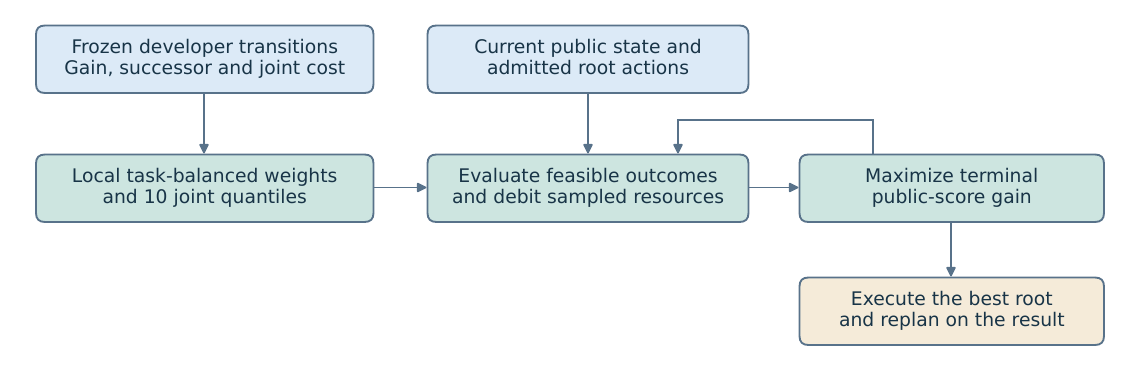}
\caption{Finite-horizon planning. Joint outcomes carry gain, successor
state, and cost. The return path recomputes values for feasible successor
states at the next depth. All depths use the same terminal objective.}
\label{fig:route-b-planning}
\end{figure}

Figure~\ref{fig:route-b-planning} summarizes the empirical planner.

Let $\xi$ be a joint draw and let $k(\xi)$ give the sampled settled token
and request costs plus one candidate. Let $F(\xi,z,b)$ indicate that
these costs fit and that the hypothetical future call satisfies the
estimated reservation. Exact root admission has already filtered the
legal set. With $\delta(\xi,z)=q'-q$, the quantities optimized after
admission are
\begin{align}
 J_h(z,b,a) &= \E_{\xi\mid z,a}\!\left[
 F(\xi,z,b)\left(\delta(\xi,z)
             + V_{h-1}(z',b-k(\xi))\right)\right], \label{eq:action-value}\\
 V_h(z,b) &= \max\bigl(\{0\}\cup\{J_h(z,b,a):a\in\mathcal A(z,b)\}\bigr).
 \label{eq:bellman}
\end{align}
We use $V_0=0$ and set continuation value to zero at the public ceiling,
after resource exhaustion, or when no operation is legal. Infeasible
outcomes contribute zero to the expected increment. Feasible child costs
are debited before evaluating continuation. The simulated incumbent keeps
its diagnostics and size if the new candidate cannot replace it. A score
improvement uses the corresponding successor observation. An edit that
creates the first usable source can change the diagnostic even at equal
public score. Each depth uses expected terminal public-score gain, with
mean token cost and fixed operator order breaking root ties. There is no
switch to a reward-per-token rollout objective.

\paragraph{Runtime and controls.}
We use $H=3$, shortened to the remaining candidate limit. States of the
recursion are memoized within a decision, with each action branching
over ten deterministic joint observations. No model calls occur inside
the planner. Only the chosen real operator executes. The matched
one-step policy uses the same admission, training distribution, score
objective, and tie-breaks with $H=1$. LinUCB uses public score, capped
stagnation, and indicators of wrong answer and timeout. It receives the
new development transitions in addition to its original development
prior, and updates its estimates with the history observed online.

\subsection{Selection lock as a search boundary}
\label{sec:stop}

For an append-only pool with immutable scores and validity, the first
valid candidate at $q=1$ is fixed by the ranking key. Later candidates
with lower score or invalidity lose on the first two keys. A later valid
full-score candidate loses on index. The source and its digest therefore
remain fixed. The runner stops at this boundary in the policy comparison.
Full historical trajectories allow us to measure the counterfactual
saved spend and the prevalence of correct programs discarded by the
arrival rule. A reranker that uses additional generated tests can break
the boundary. The appendix describes the independent oracle used to
measure the available opportunity.

\section{Experimental Protocol}
\label{sec:protocol}

\subsection{Preceding DeepSeek generation probe and scheduling pilot}
\label{sec:deepseek-pilot-protocol}

The DeepSeek experiments used the hosted Chat Completions API in
December 2026 with model ID \texttt{deepseek-flash}, which the provider
documented as serving DeepSeek-V4.1-Flash-1017.\footnote{DeepSeek API
model mapping: \url{https://api-docs.deepseek.com/}.}
The version attribution comes from the provider's alias mapping.
The client ran on WSL2 and issued HTTPS requests through Windows.
Appendix~\ref{app:runtime} gives the controller and judge environments.

Two earlier experiments informed the main protocol. The generation
probe sampled 24 test5 tasks whose first JSON-mode response
yielded no extractable code. Each task received three fresh Explore
draws, using JSON at 4,500 completion tokens, fenced Python at 4,500,
and fenced Python at 7,000. The endpoints were Python parseability,
the public ceiling, and completion truncation.

The scheduling pilot started with 99 test5 tasks and one shared
Explore draw per task. The 64 unlocked tasks entered four tight-budget
arms with up to four additional candidates, including matched horizons,
LinUCB, and the legacy planner. Tight allowance used the maximum
first-action reservation plus 5,200 tokens. The relaxed comparison used
42,000 additional tokens and the same prefixes for the matched
horizons. The pilot used the earlier planner and the fixed 256~MiB
judge. Its eligible and complete pairs are reported separately from
the main study and the Qwen pilot.

\subsection{Main DeepSeek cohorts and interventions}

\begin{figure}[!htb]
\centering
\includegraphics[width=\linewidth]{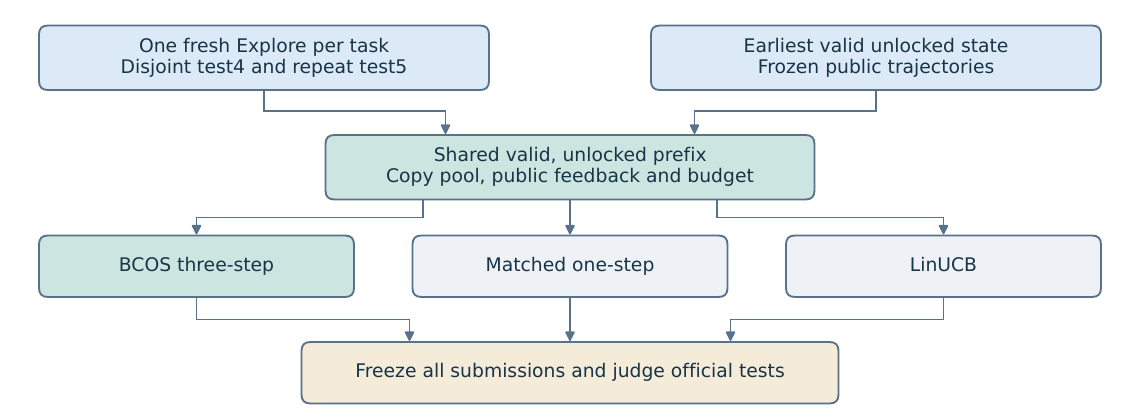}
\caption{Main DeepSeek evaluation on a shared unlocked prefix. Each arm sees
the same initial pool and budget and may add up to three candidates.
Final submissions are graded independently on official tests.}
\label{fig:route-b-paired-protocol}
\end{figure}

Figure~\ref{fig:route-b-paired-protocol} shows how the common prefix
enters the three-way comparison.

We draw problems from the LiveCodeBench code-generation-lite dataset
\citep{lcb} at a fixed repository revision.\footnote{LiveCodeBench
dataset snapshot:
\url{https://huggingface.co/datasets/livecodebench/code_generation_lite/tree/0fe84c3912ea0c4d4a78037083943e8f0c4dd505}.}
The test4, test5, and test6 labels refer to JSONL shards within that
snapshot. The disjoint cohort screened 23 complete JSONL records
recovered from downloaded test4 byte ranges, retaining medium and hard
problems absent from the registered development, prior test6, and test5
cohorts. Screening excludes common identifiers, normalized exact
duplicates, and near-duplicate problem statements at a five-token
shingle Jaccard threshold of 0.45. Seeded ordering and difficulty
screening left 10 hard and four medium problems. A separate test5 replication samples 33
hard and 12 medium problems from the preceding experiment without using
its outcomes. To increase the number of useful decision states, a
third cohort uses the earliest valid unlocked incumbent found in frozen
historical public trajectories. It selects at most one state per task,
excludes development and the other study cohorts, and never consults
historical official verdicts. The screened cohorts and public payload
digests are frozen before their corresponding policy comparisons. Disjoint means new
to our experiments. Model-provider training overlap is unknown.

Each freshly generated problem receives one common Explore call. A valid prefix below the
public ceiling enters the paired scheduling analysis, so the policies
start with the same independently generated source and public state. A
locked prefix and a prefix without a verifier-valid candidate are
accounted for when reporting the cohort flow. There is one prefix draw
per problem, and no repeated draws are used to select a favorable
prefix. On an eligible problem the policies receive the same immutable
prefix and are run in a preseeded randomized order. Every arm can add up
to three candidates. All arms stop at selection lock or their first
binding resource gate.

Every arm in the main study uses DeepSeek Flash in non-thinking mode, temperature 0.7,
and a 7,000-token completion cap. The prompt requests a fenced Python
submission. This setting follows an earlier generation probe described
in Section~\ref{sec:results}. Candidate generation is stochastic. The
controller seed fixes selection and run order; it does not seed the
remote model. The no-lock rule for entry, common prefix, prompt
interface, parent selector, resource gates, and official evaluator are
identical for the three arms.

\subsection{Main DeepSeek budget, isolation, and endpoint}

The additional token allowance is the largest reservation needed by an
eligible first action at the frozen prefix plus 6,200 tokens. This
admits every eligible first action under the token gate and exposes a
possible trade-off in later calls. The runner uses the same candidate,
request, verification, wall-time, and dollar caps across all arms.
Verification charges and abandoned requests enter the resource ledger.
The dollar ledger atomically reserves the peak-rate bound before a
request. The new experiment has a combined cap of USD~10. Requests with
unknown usage retain their conservative charge.

The online search controller sees only the public problem and test
bank. The private test paths are shadowed in an independent mount
namespace, and model-generated programs execute in a container with
network disabled. For the endpoint, a separate process loads the frozen
source and applies the official runner to public and hidden tests. The
judge uses the LiveCodeBench evaluator at a fixed
commit.\footnote{LiveCodeBench evaluator revision:
\url{https://github.com/LiveCodeBench/LiveCodeBench/commit/28fef95ea8c9f7a547c8329f2cd3d32b92c1fa24}.}
Appendix~\ref{app:runtime} identifies the Docker image used to run it.
Final judgment uses a 1~GiB memory
limit, 6 seconds per test, and 45 seconds per submission. Increasing
memory relative to the 256~MiB pilot setting addresses observed large
test-payload failures and applies uniformly to all arms. The official
endpoint credits a pass only when the full suite passes. A failed judge
process is tracked separately from a failing program. The artifact
hashes link each independently judged source to the corresponding
search submission.

\subsection{Main DeepSeek estimands and mechanism checks}

The primary reported comparison is the pooled set of 75 complete
paired problems with valid, unlocked prefixes. Its estimand is the
mean within-problem difference in official pass indicators between
the three-step and matched one-step policies for the observed cohort
mixture. The LinUCB comparison uses the same population. We report
disjoint test4 ($n=6$), repeat test5 ($n=8$), and frozen unlocked
($n=61$) as strata. The initial protocol emphasized disjoint test4.
Of its 14 starts, seven locked and one yielded no verifier-valid
prefix, leaving six paired tasks. The pooled estimand weights each
retained task equally. It describes this mixture, including the
pre-existing actionable states. We report
absolute paired differences, 95\% task-bootstrap intervals, and two-sided
paired sign-randomization $p$-values. Holm correction covers the two
planned comparisons within each reported population. The point
estimate from three-step versus one-step has no presumed direction.

For transport sensitivity, we reran every arm of each task with a
transport error in any original arm, retaining the frozen prefix and
fit. The repeat increased the per-request deadline from 30 seconds to
75 and reduced the worker count from 18 to eight. We report both
rounds on the affected subset. A second sensitivity estimate substitutes
the 42 repeated blocks into the original complete-pair population,
retaining the original blocks for the other 33 problems. The substitution
combines two operating conditions and fresh generator draws.

For mechanism checks, we replay logged states under alternative policies
while keeping their legal actions fixed. This measures when the horizon
changes a decision without comparing states visited by different search
histories. A token-blind shadow relaxes the planner's token estimate while
retaining actual root admission. We also count infeasible joint outcomes
inside the recursion, the distribution of executed operators, and each
actual stopping reason. Internal outcome counts describe enumerated nodes
and their probability calculation, with memoized computations counted
once. They are different from real API calls and from a per-run
probability of exhausting the token budget.

\subsection{Qwen pilot and same-prefix repeat}
\label{sec:qwen-protocol}

We rerun the earlier 99-task test5 pilot using Qwen4-35B-A3B\footnote{Official
Qwen model card: \url{https://huggingface.co/Qwen/Qwen4-35B-A3B}.}
with local Unsloth UD-Q4\_K\_M GGUF weights.\footnote{Unsloth quantized
checkpoint: \url{https://huggingface.co/unsloth/Qwen4-35B-A3B-GGUF/tree/main/UD-Q4_K_M}.}
FreeToken 0.2.4 served the model on a single NVIDIA GeForce RTX 4090 D.
The measured KV-cache capacity was 65,600 tokens.
Each task receives one common Qwen Explore draw. The 78 tasks
without a public lock enter the scheduling comparison, including three
with an empty first response after truncation. The pilot planner uses the
earlier score, stagnation, and diagnostic state and twelve weighted
quantiles. Qwen refits the three operator transition distributions on
14 saved development states. The original DeepSeek development records
remain available as support. Within each Qwen budget, the matched
one-step and three-step policies use the same objective and fitted model.
Tight budget also includes LinUCB and the legacy three-step scheduler.

All Qwen calls use temperature 0.7, a fenced Python prompt, disabled
thinking, and a 7,000-token completion cap. Truncated responses are
recorded with their usage and yield an empty candidate. The policies may
add up to four candidates. The tight additional allowance uses the
original first-action reservation formula plus 5,200 tokens. That formula
uses the JSON prompt length and reserves 110 more accounting units than
the equivalent Python prompt estimate. The maximum first-action
reservation is shared across the arms. The relaxed allowance is
42,000 additional tokens for the matched horizons. The request timeout
is capped at 180 seconds within the 330-second trajectory limit. Final
grading uses the pinned pilot judge with 256~MiB of memory.

The single tight-budget repeat freezes the 78 Qwen prefixes, fits,
budgets, policy settings, and judge. It regenerates continuations for
both matched horizons. The repeat is a within-cohort, same-prefix
check of sampling variation. Single-round estimates use complete
matched verdicts in that round. For the combined estimate we retain the
tasks complete in both rounds, average the two within-task policy
differences, and bootstrap and sign-randomize by task.

\subsection{Historical checks}

Earlier five- and eight-candidate experiments provide checks of the
boundary where selection is fixed. They are presented separately because
their generator format, transition estimator, budgets, and stopping rules
differed from the current protocol. The first replays an earlier lock on
frozen full trajectories. The second compares five candidates with up to
three additional attempts from the same common prefix. We also rejudge
frozen post-lock candidates in the false-lock subset to estimate an
upper bound given a hidden-label oracle. Repairs of interrupted historical
runs are maintained as a sensitivity analysis.

\section{Results}
\label{sec:results}
\subsection{DeepSeek cohort flow and official outcomes}

The controlled fit set contains \BCOSFitStates{} sampled public states
from \BCOSFitTasks{} development tasks. After filtering unusable request
records, the Explore, Reflect, and Mutate distributions contain
\BCOSFitCounts{} observations, respectively. Table~\ref{tab:flow} shows
the main cohort flow. We exclude \BCOSUnjudged{} incomplete judge blocks
from the complete-pair estimand.
The median root-query effective sample sizes, computed as
$(\sum_j w_j)^2/\sum_j w_j^2$ before quantile compression, are 11.1
for Explore, 16.5 for Reflect, and 14.3 for Mutate. Their minima are
6.7, 8.3, and 7.4. These are measures of weight concentration over
development records, whose within-task observations can be correlated.

\begin{table}[!htb]
\centering\small
\begin{tabular}{lrrrrr}
\toprule
Cohort & Tasks & Locked & Unusable & Paired & Graded \\
\midrule
\BCOSCohortRows
\bottomrule
\end{tabular}
\caption{Eligibility and complete paired verdicts. Frozen unlocked
states meet the entry criterion by construction.}
\label{tab:flow}
\end{table}

\begin{figure}[!htb]
\centering
\includegraphics[width=\linewidth]{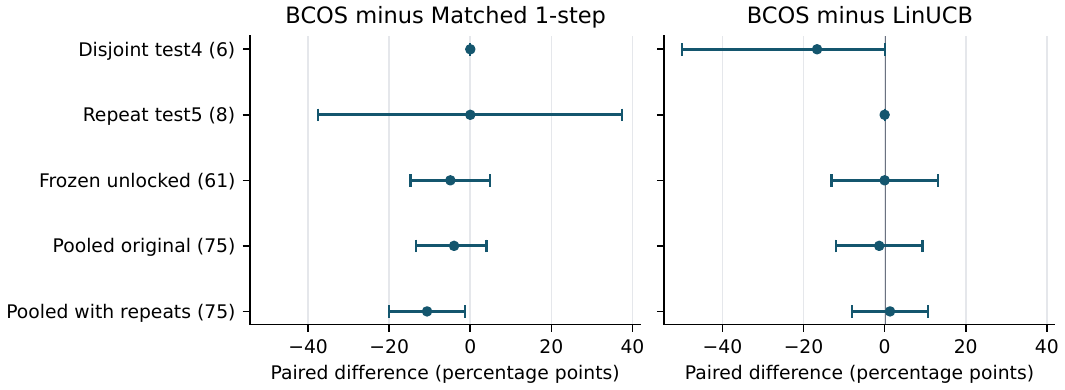}
\caption{DeepSeek paired official-pass differences between BCOS and each
comparison policy. Parentheses give complete paired problems. Both pooled
rows describe the same task mixture. The last row substitutes repeats
on the transport-affected subset.}
\label{fig:route-b-effect}
\end{figure}

Table~\ref{tab:route-b-effect} reports the pass counts and differences on
complete pairs for each stratum, the original pooled comparison, and
the sensitivity analysis that substitutes the 75-second repeats. The
original pooled comparison estimates the
average effect across the sampled mixture of new tasks, repeated tasks,
and frozen actionable prefixes. The matched one-step and LinUCB
comparisons have original pooled Holm-adjusted $p$-values \BCOSAdjOne{} and
\BCOSAdjBandit{}, respectively. Figure~\ref{fig:route-b-effect} displays
the intervals to show the precision available in each cohort.
The pooled point estimates favor the controls. The disjoint cohort is
small, and zero-width bootstrap intervals there can arise when every
observed pair ties. Such an interval describes the empirical distribution
and leaves population equivalence unresolved.
Against matched one-step, BCOS won 4 tasks, lost 7, and tied 64.
Against LinUCB, it won 8, lost 9, and tied 58. The corresponding exact
paired two-sided tests are $p=0.549$ and $p=1.000$ before adjustment.

\begin{table}[!htb]
\centering\small
\setlength{\tabcolsep}{4pt}
\begin{tabular}{lrrrrll}
\toprule
 & & \multicolumn{3}{c}{Official passes} & \multicolumn{2}{c}{BCOS difference with 95\% CI} \\
\cmidrule(lr){3-5}\cmidrule(lr){6-7}
Cohort & $n$ & 3-step & 1-step & LinUCB & vs. 1-step & vs. LinUCB \\
\midrule
\BCOSResultRows
\bottomrule
\end{tabular}
\caption{Main DeepSeek study results on complete pairs. The pair is the problem.
Differences and 95\% bootstrap intervals are in percentage points.
The last row substitutes the 75-second repeats on 42 transport-affected
tasks and retains the original results on 33 tasks.}
\label{tab:route-b-effect}
\end{table}

\subsection{DeepSeek decision and execution anatomy}

The policy replay agrees with the actions in the execution log.
The three-step and matched one-step policies differ on
\BCOSDisagreements{} of \BCOSDecisionCount{} logged BCOS decisions with
multiple legal actions. With three, two, or one candidate slots left,
the disagreement counts are \BCOSRemaining{}, respectively. The
one-step shadow with relaxed internal token accounting differs from
the logged BCOS action \BCOSBlindDiff{} times. Relaxing the BCOS token
estimate and keeping the horizon fixed changes the action
\BCOSFreeDiff{} times in the same states. The planner checks
\BCOSNodes{} joint outcomes in these replays. It rejects
\BCOSRejects{} at the modeled token gate. Table~\ref{tab:operators}
describes the real executions and the admission stops.
Reconstructing the final admissible prompts confirms that all 79
admission stops among the 225 continuations are due to token allowance.
No admission stop depends on the dollar gate in this comparison.

\begin{table}[!htb]
\centering\small
\begin{tabular}{lrrrrr}
\toprule
Policy & Explore & Reflect & Mutate & Admission stops & Tail tokens \\
\midrule
\BCOSOperatorRows
\bottomrule
\end{tabular}
\caption{Executed candidate slots and percentages, all paired starts.
Admission stops occur when the runner has no legal action that fits the
remaining token and dollar allowances. Tail tokens omit the inherited
prefix and include conservative charges for unknown usage.}
\label{tab:operators}
\end{table}

The follow-up experiment makes \BCOSCalls{} peak-accounted API requests,
including development and common-prefix generation. Of these,
\BCOSLength{} report reaching the completion cap. The ledger reconciles
the calls to USD~\BCOSSpend{} under the specified rates.

\paragraph{Edit choices under the token gate.}
In the main DeepSeek run, Explore accounted for 105 of 111 three-step
slots (94.6\%) and 92 of 110 one-step slots (83.6\%). Reflect accounted
for 5 of 111 (4.5\%) and 17 of 110 (15.5\%), respectively. In all ten
same-state horizon disagreements, three-step chose Explore and the
matched one-step policy chose Reflect. The modeled token gate rejected
154,721 of 361,640 enumerated outcomes (42.8\%). With Reflect and Mutate
requiring larger initial reservations in the development probe, the
replay is consistent with lookahead favoring cheaper fresh samples when
edits leave less room for follow-up. The 42.8\% is an aggregate over
modeled outcomes and cannot identify the effect of dropping edits on
official passes.

\subsection{DeepSeek transport sensitivity}

Transport errors affected at least one original arm on 42 of the 75
pooled tasks (56\%). All 42 blocks had complete official verdicts in both
rounds. Table~\ref{tab:transport-affected} shows how transport reliability
and official passes changed.

\begin{table}[!htb]
\centering\small
\setlength{\tabcolsep}{4pt}
\begin{tabular}{lrrrrl}
\toprule
 & & \multicolumn{3}{c}{Official passes} & \\
\cmidrule(lr){3-5}
Round & Faulted arms & 3-step & 1-step & LinUCB & 3-step minus 1-step (95\% CI) \\
\midrule
\BCOSTransportRows
\bottomrule
\end{tabular}
\caption{Same 42 DeepSeek tasks selected for a transport fault in any
original arm. Each round has 126 arms. Pass counts are out of 42 per
policy. Differences and bootstrap intervals are in percentage points.}
\label{tab:transport-affected}
\end{table}

The substitution in Table~\ref{tab:route-b-effect} changes the pooled
counts from 28, 31, and 29 to 29, 37, and 28 for three-step, one-step,
and LinUCB, respectively. The three-step minus one-step estimate is
$\BCOSRepairEffect{}$ points (95\% percentile bootstrap CI
$\BCOSRepairCI{}$), with \BCOSRepairWins{} wins, \BCOSRepairLosses{}
losses, and \BCOSRepairTies{} ties. The exact paired two-sided test gives
$p=\BCOSRepairExact{}$. The bootstrap interval and exact test summarize
uncertainty differently with only 14 discordant pairs. The substituted
estimate describes the fault-selected replay under mixed conditions.

Among requests on the 42 affected tasks, the original run logged
\BCOSShortFailedTotal{} transport errors, including
\BCOSShortTimeouts{} timeouts. Explore accounted for
\BCOSShortFailedExplore{} of these errors. Matched one-step obtained
successful Reflect responses on \BCOSShortHOneReflectSuccess{} of
\BCOSShortHOneReflect{} Reflect requests originally and
\BCOSLongHOneReflectSuccess{} of \BCOSLongHOneReflect{} on repeat.
The six additional one-step passes coincide with fewer transport
faults and fresh draws. The observed Reflect counts provide no evidence
of a larger number of successful repairs after the deadline was raised.
Collection, primary evaluation, and the transport repeat reconcile
to 760 API requests and USD~3.6757 under peak-rate accounting.

\subsection{Preceding DeepSeek generation probe and scheduling pilot}

In the preceding generation probe, we sampled 24 problems from a group
whose first response yielded no extractable source. A JSON prompt with a
4,500-token completion cap yielded 8 parseable programs, of which 4
reached the public ceiling. A Python-code prompt at 4,500 yielded 13
parseable programs and 8 ceiling scores. The Python prompt at 7,000
yielded 19 parseable programs and 12 ceiling scores. The corresponding
completion-cap counts were 10, 12, and 5. These public outcomes measure
recovery from a known generation failure mode.

In the preceding 99-problem scheduling pilot, 64 tasks entered the
paired search. On 61 complete pairs, the three-step planner, its matched
one-step policy, LinUCB, and the historical three-step planner passed
17, 16, 12, and 19 tasks under tight admission. The matched comparison
used 383,870 versus 437,658 tail tokens across the 64 starts, a 12.3\%
reduction for three steps (task-bootstrap CI 1.0\% to 23.1\%). With
the token allowance relaxed at the same prefixes, both new horizons
passed 19 of 61. The estimated tight-minus-relaxed interaction for the
added value of lookahead was $+1.6$ points (95\% CI $[-11.5,+13.1]$).
This preliminary contrast establishes sensitivity of the resource gate.
It leaves the accuracy interaction uncertain.

\subsection{Qwen outcomes and continuation variability}
\label{sec:qwen-results}

Of 99 Qwen first draws, 96 yielded parseable Python and 21 reached the
public ceiling. On the same 24 previously selected generation-probe
problems with the Python prompt and 7,000-token cap, Qwen and DeepSeek
yielded 22 and 19 parseable candidates, respectively. Qwen reached the
public ceiling on three problems and DeepSeek on twelve. Two Qwen and
five DeepSeek requests hit the completion cap. This comparison is
conditional on the earlier JSON failures. The clients also handle
partial completions differently, as Qwen discards them and DeepSeek
attempts extraction.

\begin{figure}[!htb]
\centering
\includegraphics[width=\linewidth]{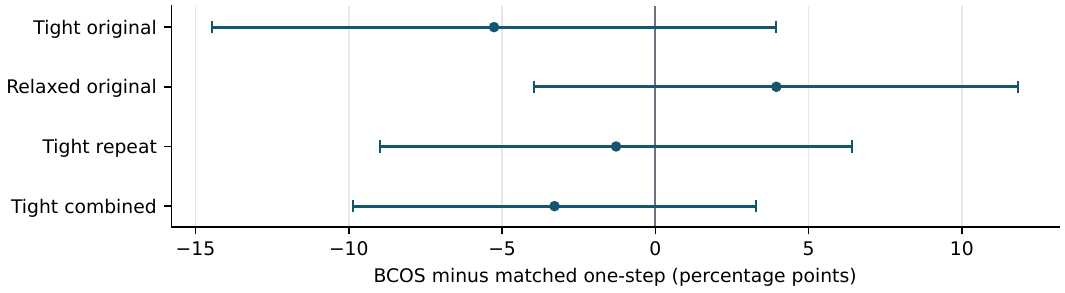}
\caption{Qwen matched-horizon effects. The relaxed comparison uses the
original prefixes. The combined tight row summarizes the original
tight and repeat draws on their common set of completed tasks.}
\label{fig:route-b-qwen}
\end{figure}

Table~\ref{tab:route-b-qwen} and Figure~\ref{fig:route-b-qwen} give the
official Qwen outcomes. Two original tight-budget tasks had judge
process failures. The initial tight comparison gives 5 wins, 9 losses,
and 62 ties for three-step against matched one-step (exact paired
$p=0.424$). Before official grading, the three-step and one-step
policies reached the public ceiling on 31 and 27 of the 78 eligible
tasks. This four-task public advantage reverses in the official
comparison. Under relaxed admission the estimated effect was
$+3.9$ percentage points. The difference of the tight and relaxed
effects was $-9.2$ points (exploratory paired $p=0.094$).

\begin{table}[!htb]
\centering\small
\setlength{\tabcolsep}{3.5pt}
\begin{tabular}{lrrrrrl}
\toprule
 & & \multicolumn{4}{c}{Official passes} & \\
\cmidrule(lr){3-6}
Comparison & $n$ & 3-step & 1-step & LinUCB & Legacy &
3-step minus 1-step (95\% CI) \\
\midrule
\BCOSQwenRows
\bottomrule
\end{tabular}
\caption{Qwen pilot and tight repeat. The individual rows count
complete paired tasks. The combined row counts 152 task-round pairs
from the same 76 tasks, clustered by task. Differences and intervals
are in percentage points.}
\label{tab:route-b-qwen}
\end{table}

The repeat produced 4 wins, 5 losses, and 69 ties for three-step
(exact paired $p=1.000$). On the 76 tasks shared across both tight
rounds, three-step kept 13 passes with three gains and three losses.
One-step fell from 17 passes to 14 with four gains and seven losses.
Both policies failed the two additional tasks whose original judges
exited. The combined task-clustered test gives
$p=\BCOSQwenCombinedP{}$.

In the original tight Qwen run, three-step executed 30 Reflect slots
out of 216 (13.9\%), compared with 51 out of 212 (24.1\%) for matched
one-step. The pilot uses a different planner state and fit, so this
reduction shows a similar shift away from Reflect under another
configuration. The initial relaxed comparison points in the other
direction on official passes. The descriptive shift in operators
leaves the mechanism behind the hidden outcomes uncertain.

The Qwen token gate ended \BCOSQwenTightStops{} of 312 original tight
continuations and none of the 156 relaxed continuations. It also ended
\BCOSQwenRepeatStops{} of 156 tight repeat continuations. Across all
78 starts, three-step used \BCOSQwenOriginalExtra{}\% more tail tokens
than matched one-step in the original tight round and
\BCOSQwenRepeatExtra{}\% more in the repeat. Both measurements differ in
direction from the token saving in the earlier DeepSeek pilot.

\subsection{Historical lock and continuation checks}

In 92 historical five-candidate runs, replaying the public lock would
preserve every submitted source while saving 43.4\% of accounted
tokens (95\% CI 31.4\% to 56.8\%). Among 76 locked runs, the fixed
selector passed 51 and 25 failed. The independent suffix oracle raises
the same denominator to 55 of 76, an increase of 5.3 percentage points.
Six of 48 unique suffix programs passed and covered four previously
failed runs. These passing codes demonstrate the scope for a selector
that can distinguish tied programs using information available at
inference time.

In the separate five-to-eight continuation study, 69 of 115 conditions
passed at either budget. Eighty-six cases were locked at the shared
prefix, 28 entered the branch comparison, and one produced no candidate
after interruption. BCOS continuation changed three submissions across
the 28, improved public score in one, and produced no official
improvement. Ten of the 28 had at least one interrupted branch or
prefix. Seventeen fully completed blocks showed no BCOS public-score
gain and one fully completed block showed a gain. Four BCOS arms used
fewer than three additional candidates. Independent reruns from the
eight available frozen interruption snapshots yielded no previously
failed arm passing. For four interrupted prefixes rerun with fresh
generation, one locked and passed, and all nine continuations in the
three unlocked cases failed the official suite.

Same-state replay on that legacy BCOS continuation visited 73 decisions
with multiple legal actions. The budget-aware and budget-blind one-step
controls each agreed in 60 of 73 decisions. BCOS executed 20 Explore,
39 Reflect, and 16 Mutate slots. The historical lookup used exact
support in 3,625 of 7,835 sampled Reflect queries, quality-level support
in 576, and the global Reflect pool in 3,634. None of 7,008 legacy
rollout paths terminated because of an over-budget draw. A separate
3,357 paths ended after the feasible-future action set became empty.
These counts refer to the earlier bucketed scheduler and its resource
gates. They explain why the new experiment measures actual admission
pressure and uses a smoothly weighted fit.

\section{Discussion}
\label{sec:limitations}

\paragraph{When a planner can help.}
The planning question is sharpest when an expensive operation can absorb
the allowance needed for a useful follow-up and the incumbent can still
be displaced. Empirical cost estimates let the controller plan locally
without another model call. A change in the chosen action is
necessary for the horizon to change the generated trajectory at the
same state. Even where token limits bind, the available operators can
have similar continuation values. In the main DeepSeek study, the
three-step scheduler's preference for fresh samples is consistent with
a conservative response to tight admission. If edit outcomes often
leave too little room for another action, the terminal public-score
objective can favor the cheaper Explore branch. This preference can
sacrifice an opportunity to repair an informative incumbent. The
logged choice switches and token-gate checks support this explanation
at the decision level. Establishing its effect on hidden passes would
require an intervention on edit admission or cost forecasts with the
transport settings held fixed. The repeat changes transport conditions
and generator draws at the same time, and the operator logs do not
attribute its pass changes to Reflect.

\paragraph{Observation and model resolution.}
The development interventions balance action choices on sampled states.
They do not balance the diagnostics observed after a call. The empirical
model can miss shifts between problem difficulties and post-edit states.
Ten deterministic quantiles also coarsen the transition tails. The
public-score reward saturates when public examples are weak, and the
planner observes only public evidence. The frozen-suffix oracle quantifies
one consequence of this constraint. A stronger selector changes the
terminal target for scheduling and needs its own controlled evaluation.

\paragraph{Inference and scope.}
Even after increasing the number of eligible tasks, the precision depends
on how often the two policies disagree in pass outcomes. A confidence
interval crossing zero leaves both gains and losses compatible with the
sample. Both studies use Python, a fixed public selector, and a tight
allowance designed to activate the token gate. Their generator, planner
fit and state, cohort eligibility, and judge memory differ. The Qwen
results provide within-model evidence under another configuration. They
leave the isolated effect of swapping generators unresolved. Reusing
the same Qwen prefixes estimates variation downstream of the prefix. The
fixed-resource official endpoint includes algorithm timeouts under the
specified case and submission limits. Run-time changes relative to the
historical campaigns are documented in the appendix.

\section{Conclusion}

\method{} makes the cost of taking another action part of a finite-horizon
operator decision and uses one objective throughout its lookahead. The
measured admission costs differ across operators and can end search
before the candidate cap. \BCOSConclusionResult{} The measured action
changes establish that the planning mechanism is active. The official
outcomes leave a reliable accuracy advantage unestablished. The
transport-substituted DeepSeek estimate is $\BCOSRepairEffect{}$ points
against matched one-step (95\% CI $\BCOSRepairCI{}$). In Qwen,
the tight-budget repeat narrows the observed deficit against matched
one-step from four passes to one. The combined interval remains
compatible with gains and losses, and three-step uses more tokens in
both tight rounds. The frozen suffix
analysis separates the opportunity to generate a correct candidate from
the ability of an arrival-ordered public selector to submit it.

\paragraph{Availability.}
The implementation, sample data, frozen task manifests, result tables,
and per-call and candidate traces are available at
\url{https://github.com/caili5104-811229/bcos-program-search}.
The repository README documents offline verification and local
grading with the pinned upstream benchmark. The accompanying source
archive contains the manuscript and figures needed to rebuild this PDF.
Appendix~\ref{app:implementation} identifies the experiment scripts
and the structure of the evidence release.

\bibliographystyle{plainnat}
\bibliography{references}
\clearpage
\appendix
\section{Implementation and Reproduction}
\label{app:implementation}

\subsection{Online decision and main DeepSeek empirical model}

The policy consumes a frozen fit table and either an empty pool or a
common-prefix snapshot. Figure~\ref{fig:route-b-online} gives the online
decision, including the runner's admission and recalculation of the
actual public state. Constants are shared by the two matched horizons.

\begin{figure}[!htb]
\small
\hrule\medskip
\begin{enumerate}
\item Choose the incumbent by public score, validity, and arrival order.
      Return its source after lock or any binding outer resource gate.
\item Render prompts for legal operators and apply the token reservation
      and dollar admission checks. Return the incumbent if none fit.
\item If several operators fit, evaluate Equations~\eqref{eq:action-value}
      and~\eqref{eq:bellman} with the configured horizon and use the
      stated tie-breaks. A single eligible operator is executed directly.
\item Reserve and execute the selected request. Account for retries and
      run the public verifier in the sandbox. Append the new candidate and
      actual resource charges. Return to step 1.
\end{enumerate}
\medskip\hrule
\caption{Online BCOS loop. The offline development planner evaluates
hypothetical transitions within step 3. Only step 4 calls the generator.}
\label{fig:route-b-online}
\end{figure}

For state components $(q,\ell,e,c,f,m)$ and a development state indexed
by $j$, the distance in Equation~\eqref{eq:weight} is
\begin{align*}
 d(z,z_j) ={}& 3|q-q_j| + \mathbf 1_{e\ne e_j} + |c-c_j| + |f-f_j| \\
              &+0.2|m-m_j|+0.3|\min(\ell,3)-\min(\ell_j,3)| .
\end{align*}
The ten quantiles are the midpoints $(i+1/2)/10$ for $i=0,\dots,9$.
A stable sorted order by cost, reservation, gain, and task ID defines
the empirical CDF. If a record is selected more than once, each selection
counts in the expectation. A hypothetical edit's estimated admission
reserve is the record's original bound plus 750 times the change in
source-size bins, with the realized cost also required to fit. The
source-size correction is applied only in the future, because the actual
root prompt has already been checked.

LinUCB uses a ridge matrix initialized to identity, public score,
half the stagnation capped at two, indicators for wrong answer and
timeout, and an intercept. Its reward is the observed score increment
per thousand accounted tokens. Its exploration coefficient is 0.15.
The per-operator model uses observed history and frozen development
records. The code path for the two BCOS horizons is shared. Root ties
use mean accounted token cost, then Explore, Reflect, and Mutate order.

\subsection{Controller, model serving, and judge environments}
\label{app:runtime}

The DeepSeek controller and analysis ran on Ubuntu 24.04 under WSL2
with Python 3.12.3 and NumPy 2.2.6. The client sent requests to
\texttt{api.deepseek.com} through Windows. The provider managed model
inference and its hardware. In the original main comparison the request
deadline was 30 seconds and the worker pool had 18 workers. The
transport rerun used 75 seconds and eight workers.

The Qwen controller used Python 3.10 and NumPy 1.26.4 on an Ubuntu
22.04.5 server. It called the local service over loopback with three
workers in the original pilot. FreeToken 0.2.4\footnote{FreeToken release:
\url{https://github.com/FlashML-org/FreeToken/releases/tag/v0.2.4}.}
ran with PyTorch \texttt{2.14.1+cu130}, NVIDIA driver 595.58.03, and a
single NVIDIA GeForce RTX 4090 D (24~GiB class). The two Unsloth GGUF
shards were fetched from the ModelScope mirror.\footnote{Download source:
\url{https://www.modelscope.cn/models/unsloth/Qwen4-35B-A3B-GGUF}.}
Serving used text-only
mode, mixture-of-experts offload to host memory, and a KV reservation of
65,536 tokens. The measured pool held 1,025 pages of 64 tokens.
The run records identify the quantization and shard names. An exact
mirror revision and shard checksums were unavailable for verification.

Both controllers used the same Docker judge image (local SHA-256 image
ID below), with Python 3.12.16 in the container. The main DeepSeek
endpoint used 1~GiB of memory per judgment. The earlier DeepSeek and
Qwen pilots used 256~MiB. The test and submission deadlines for the main
DeepSeek endpoint were 6 and 45 seconds, respectively.

\begin{quote}\small
\nolinkurl{sha256:6a4ac8f2f08296da16c284fae17496ce633376bf2681dfce1cddf77b9e660030}
\end{quote}

\subsection{Dataset and run records}

The main DeepSeek driver \path{scripts/run_route_b.py}, policy model
\path{scripts/route_b_model.py}, and replay scripts are in the public
repository linked in Availability. Its evidence directories contain
public payload digests,
run plans, fitted rows, candidate pools, scheduler events, submissions,
judge receipts, and the API spend ledger. Development interventions
and historical snapshots retain source run IDs and snapshot hashes.
The pooled comparison requires complete official verdicts for all
three arms. Peak-rate estimates retain charges for unresolved requests.

The pooled transport substitution joins the original and repeat arms by
task identifier and verifies that all three arms share their original
prefix. Each independent grade is matched to its frozen submission by
hash. The analysis replaces all three outcomes on each of the 42 affected
tasks, then recomputes the paired effects from the resulting 75 tasks.
Request logs distinguish per-request transport errors from the indicator
of any transport fault in an arm.

The dataset revision is
\nolinkurl{0fe84c3912ea0c4d4a78037083943e8f0c4dd505}.
The test4 range receipt lists 17 byte intervals and SHA-256 hashes for
the downloaded bytes, along with the number of complete JSONL records
recovered from each interval. The upstream SHA-256 LFS object ID for
\path{test4.jsonl} is
\nolinkurl{d711138ddaebfcf5f8ec6a4283ee677298c0f5c5d374a235af92aaf0584510da}.
The main cohort manifest records task IDs, difficulty, cohort labels,
public payload hashes, and origin run IDs for the frozen prefixes.
The main controller seed was 202612083, with seed 202612084 for the
stratified test5 draw. The test5 replication had 31 locked and six
unusable starts among 45 tasks. The 61 frozen eligible starts contained
41 hard and 20 medium tasks. All 75 eligible DeepSeek blocks received
complete verdicts in the original round.

The paired interval uses 10,000 bootstrap draws over tasks and takes
the empirical 2.5th and 97.5th percentiles. The Monte Carlo sign test uses
10,000 random sign assignments with a plus-one correction. Both use
seed 20261207. The separately reported exact tests for a single round use
the binomial distribution of wins among discordant pairs. For the
two-round Qwen estimate, both resampling procedures operate on the mean
of the two within-task differences.

The public-only search process hides the private fixture directory.
Final grades retain only verdict summaries and source hashes. The
private benchmark payload is obtained from the pinned benchmark for
local evaluation.

\subsection{Qwen evidence and accounting}

The original fit retains twelve usable transitions
for each of Explore, Reflect, and Mutate from 42 development calls.
The original Qwen campaign reconciles \BCOSQwenOriginalCalls{} calls
across development, prefix, tight, and relaxed stages, including
\BCOSQwenOriginalLength{} capped completions. The tight repeat reconciles
\BCOSQwenRepeatCalls{} new calls, including \BCOSQwenRepeatLength{}
capped completions. These local calls have no metered API fee. The
token ledger records charges independently of the DeepSeek dollar
ledger.

The repository evidence directories \path{evidence/bcos-qwen} and
\path{evidence/bcos-qwen-repeat} contain the metrics, budget receipts, paired
verdicts, and frozen repeat plan used to render the Qwen table and
figure. The repeat plan stores each original run ID, common prefix ID,
and exact per-arm budget. Official grading begins after search and
ledger verification. The separate LinUCB-only repeat stopped after
28 of 78 search trajectories and had no official grades. It contributes
no repeat outcomes. The released traces contain prompt fingerprints,
token usage, timing, completion status, and extracted candidate code.
The pinned benchmark provides the test payloads for local evaluation.

\subsection{Suffix oracle and execution provenance}

For the suffix oracle, we locate each lock in the pool of the 92
five-candidate historical runs. The observed final submission is already
correct for 51 of the 76 locked runs. Of the 25 locked failures, 17 contain
distinct valid post-lock candidates. We deduplicate candidate sources by
task and source hash, independently grade those 48 programs, and credit
a lock condition when any suffix program passes all official cases.
The resulting conditional oracle uses official labels only after search.

\paragraph{Provenance Note.}
The historical expanded and five-to-eight studies use a bucketed
three-step scheduler trained on 850 development transitions. Its rollout
heuristic used gain per token. The current scheduler uses the terminal
objective at every depth. The earlier restricted-action execution remains
an engineering record outside the operator-effect analyses. For the 12
interrupted conditions, eight reruns reused saved prefixes and four
regenerated the prefix. The latter are a separate sensitivity check.

\end{document}